\documentclass[letterpaper, 10 pt, conference]{ieeeconf}

\IEEEoverridecommandlockouts
\renewcommand{\iedlistdecl}{\setlength{\labelindent}{0pt}\setlength{\itemsep}{1.5pt}}
\usepackage[T1]{fontenc}
\usepackage{mathptmx}
\usepackage{amsmath,amssymb,amsfonts}
\DeclareMathAlphabet{\mathcal}{OMS}{cmsy}{m}{n}
\usepackage{graphicx}
\usepackage{booktabs}
\usepackage{multirow}
\usepackage{array}
\usepackage{tabularx}
\newcolumntype{Y}{>{\centering\arraybackslash}X}
\usepackage[table]{xcolor}
\definecolor{laromint}{HTML}{E5F8F0}
\newcommand{\rankone}[1]{\textbf{#1}}
\newcommand{\ranktwo}[1]{\underline{#1}}

\newcommand{\larorow}{%
  \specialrule{0pt}{2.3pt}{0pt}%
  \rowcolor{laromint}}
\newcommand{\larobottomrule}{\specialrule{\heavyrulewidth}{0pt}{\belowrulesep}}

\usepackage{cite}
\usepackage{url}
\usepackage{microtype}
\usepackage[font=footnotesize,hypcap=false]{caption}
\makeatletter
\let\NAT@parse\undefined
\makeatother
\usepackage[
  pdfborder={0 0 0.7},
  citebordercolor={0 1 0},
  linkbordercolor={1 0 0}
]{hyperref}

\renewcommand{\arraystretch}{1.12}
\DeclareRobustCommand{\figpanelmark}[2]{%
  \begingroup
  \setlength{\fboxsep}{0.65pt}\setlength{\fboxrule}{0.32pt}%
  \fcolorbox[HTML]{#1}{FFFFFF}{\textcolor{black}{(#2)}}%
  \endgroup}
\newcommand{\methodname}{LARO}
\newcommand{\subtopic}[1]{\par\vspace{3.5pt}\noindent\textbf{#1}\enspace}

\title{\LARGE\bfseries
LARO: Look-Ahead and Roll-Out with a Dual-Mode World-Action Model for Visual Navigation
}

\author{Zonghui Hua$^{1,*}$, Hao Su$^{1,*}$, Yuehao Huang$^{1}$, Jingke Wang$^{1}$,
Xiaoman Wang$^{1}$, Yong Liu$^{1}$, and Jiajun Lv$^{1,\dagger}$%
\thanks{$^{*}$These authors contributed equally to this work.
$^{1}$All authors are with Zhejiang University, Hangzhou, China.
$^{\dagger}$J.~Lv is the corresponding author.}%
\thanks{This work has been submitted to the IEEE for possible publication. Copyright may be transferred without notice, after which this version may no longer be accessible.}%
}

\IEEEaftertitletext{%
  \vspace{-0.2\baselineskip}%
  \noindent\begin{minipage}{\textwidth}
  \centering
  \includegraphics[width=\textwidth]{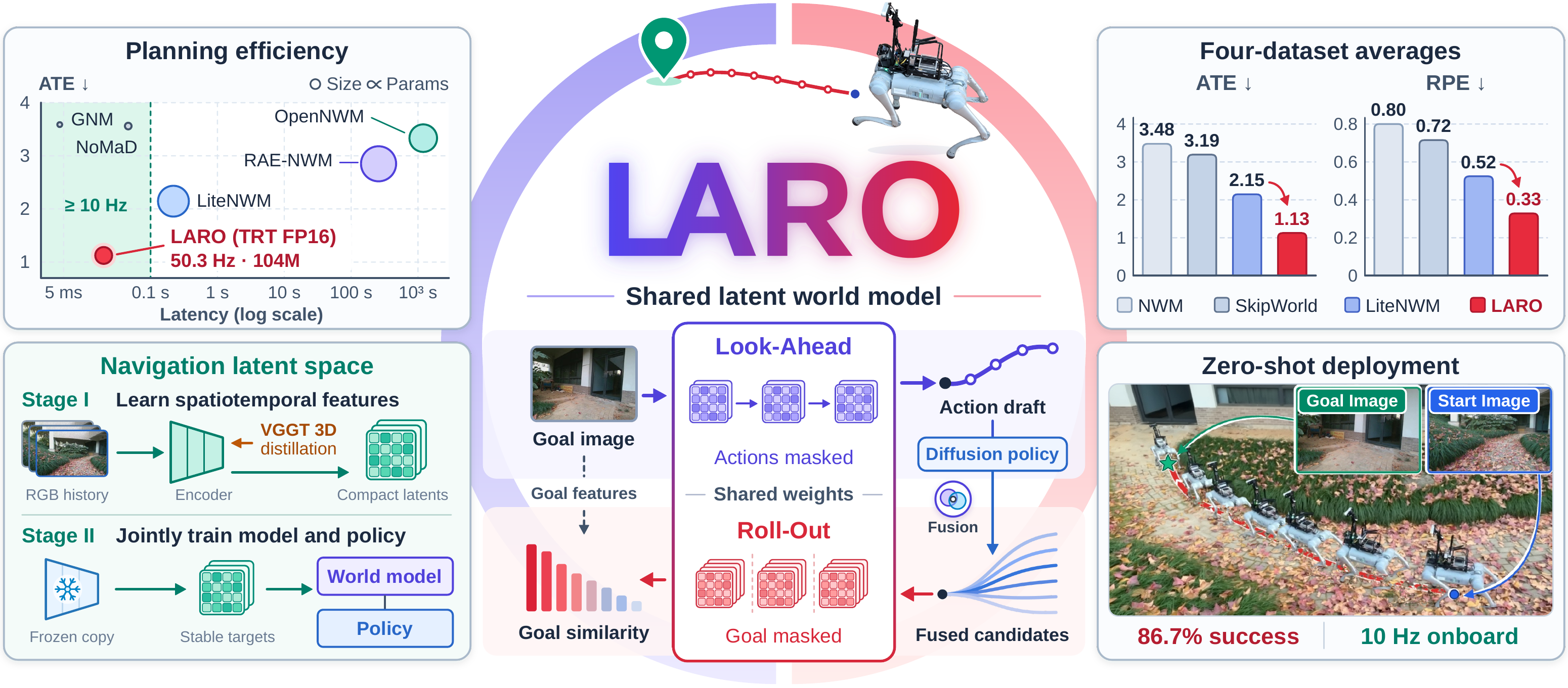}
  \captionof{figure}{\textbf{Overview of \methodname{}.} A shared latent world model guides trajectory generation and evaluation. In \textit{Look-Ahead} mode, a goal-conditioned draft guides diffusion sampling and is fused with each sampled trajectory. In \textit{Roll-Out} mode, the model masks the goal and predicts visual outcomes in parallel for ranking by similarity to the goal image. Two-stage training constructs a compact, navigation-aligned spatiotemporal latent space. \methodname{} achieves the lowest mean ATE and RPE across four datasets, runs at 50\,Hz on an RTX~3090, and achieves 86.7\% zero-shot success at 10\,Hz on a quadruped.}
  \label{fig:teaser}
  \end{minipage}%
  \vspace{\dbltextfloatsep}%
}

\begin{document}
\bstctlcite{IEEE:author-limit}

\maketitle
\thispagestyle{empty}
\pagestyle{empty}

\begin{abstract}
Image-goal visual navigation requires balancing fast reactive control with forward planning: end-to-end policies lack action verification, whereas generative world models incur high diffusion latency. We propose \methodname{} (\textit{Look-Ahead and Roll-Out}), a dual-mode world-action model that uses one latent world model to guide trajectory generation and evaluate candidates in real time. Look-Ahead predicts goal-conditioned future states and decodes a draft via inverse dynamics to guide diffusion sampling and fusion. Roll-Out masks the goal to predict all candidates' visual outcomes in one pass, then ranks them by similarity to the goal image. To avoid costly pixel reconstruction, we learn a compact latent space for navigation in two stages. Stage~I combines spatiotemporal fusion, navigation supervision, and VGGT distillation to encode ego-motion and 3D geometry. Stage~II freezes an encoder copy to provide stable future latent targets. \methodname{} reaches 1.13/0.33 macro ATE/RPE across four real-world navigation datasets, 41.5\% simulation and 86.7\% zero-shot quadruped success rates with substantially fewer collisions, and 10\,Hz onboard deployment. Project page: \url{https://laronav.github.io/}.
\end{abstract}


\section{Introduction}

Image-goal visual navigation requires predicting safe, dynamically feasible local trajectories solely from onboard monocular RGB history observations and a target image, without pre-built metric maps or external localization. End-to-end visuomotor policies, such as GNM~\cite{gnm}, ViNT~\cite{vint}, NoMaD~\cite{nomad}, and NavDP~\cite{navdp}, enable real-time control but lack explicit forward dynamics to anticipate action consequences, particularly under large viewpoint changes, complex terrain, and ambiguous intersections. Navigation world models, including NWM~\cite{nwm}, OpenNWM~\cite{opennwm}, RAE-NWM~\cite{raenwm}, SkipWorld~\cite{skipworld}, and SWAM~\cite{swam}, introduce visual foresight by predicting future observations or latent representations. However, visual generation and trajectory optimization often incur substantial computational overhead. Balancing real-time responsiveness with visual foresight therefore remains a central challenge in visual navigation.

Modeling world dynamics in a compact latent space can substantially reduce the computational cost of future prediction by avoiding pixel-level reconstruction. In JEPA-style latent predictive architectures~\cite{ijepa}, jointly updating the target encoder can introduce representation collapse and target drift. Supervising with frozen general-purpose single-frame features preserves stationarity, but lacks explicit inter-frame ego-motion cues, 3D geometry, and traversability priors, while leaving an asymmetry between multi-frame roll-outs and single-frame goal matching. Constructing a compact, stationary latent space that captures navigation-relevant spatiotemporal and geometric information therefore remains challenging.

Recent advances in lightweight world models and world-action models (WAMs) have improved inference efficiency. LiteNWM~\cite{litenwm} accelerates latent roll-outs but serves only as a passive scorer over external proposals without directly leveraging world-model foresight to guide action generation, whereas Fast-WAM~\cite{fastwam} drops test-time future roll-outs altogether in exchange for throughput. InJePA~\cite{injepa} uses predicted action outcomes to guide each subsequent intention. How to reduce sequential computation while using world models for both trajectory generation and evaluation remains an open question.

To address these challenges, we propose \methodname{} (\textit{Look-Ahead and Roll-Out}, Fig.~\ref{fig:teaser}), a dual-mode world-action model that reuses a single lightweight latent world model through complementary conditioning masks to guide diffusion-based trajectory generation and evaluate candidates in parallel, thereby balancing real-time responsiveness with visual foresight. In Look-Ahead (LA) mode, the model masks actions and predicts goal-conditioned future latents, decoding a trajectory draft via inverse dynamics to guide diffusion sampling and fusion. In Roll-Out (RO) mode, it masks the goal and predicts all candidates' visual outcomes in parallel for goal-similarity ranking.

Furthermore, we adopt a two-stage training strategy to construct a compact, navigation-aligned latent space for efficient world modeling. Stage~I combines multi-frame spatiotemporal fusion, navigation supervision, and training-only VGGT~\cite{vggt} distillation to encode ego-motion and 3D geometric priors. Stage~II freezes a copy of the encoder to provide stationary future latent targets, mitigating the risk of representation collapse and target drift while enabling efficient latent prediction without pixel reconstruction. A lightweight projection further aligns multi-frame latent predictions with single-frame goal features for trajectory evaluation.

The main contributions of this work are summarized as follows.
\begin{itemize}
\item We propose \methodname{}, a dual-mode world-action model that uses complementary action and goal masks to switch a single latent world model between full-horizon action drafting and parallel candidate evaluation.
\item We develop a two-stage training strategy that constructs a compact, navigation-aligned spatiotemporal latent space enriched with ego-motion and 3D geometric priors, enabling stable and efficient future prediction without pixel-level reconstruction.
\item We validate \methodname{} in open-loop tests on four datasets and zero-shot closed-loop experiments in simulation and on a real quadruped. \methodname{} consistently outperforms the evaluated baselines, achieving success rates of 41.5\% in simulation and 86.7\% on the quadruped while supporting 10\,Hz onboard deployment.
\end{itemize}

\section{Related Work}

\subsection{Cross-Embodiment Visual and Image-Goal Navigation Policies}
Learning-based visual navigation has evolved from environment-specific policies toward generalizable navigation policies across diverse robot embodiments. GNM~\cite{gnm} and ViNT~\cite{vint} demonstrated the effectiveness of learning shared navigation representations from heterogeneous robotic datasets. NoMaD~\cite{nomad} introduced goal masking into diffusion policies to unify goal-directed navigation and goal-agnostic exploration. NavDP~\cite{navdp} combined diffusion-based trajectory generation with a learned critic for trajectory selection, enabling zero-shot sim-to-real transfer. STRNet~\cite{strnet} further enhanced spatiotemporal representations through dynamic graph aggregation and multi-scale temporal differencing. These policies, however, generally lack explicit prediction of the visual consequences of candidate actions.

\subsection{Navigation World Models and World-Action Models}
Navigation world models introduce visual foresight by explicitly modeling action-conditioned future observations. NWM~\cite{nwm} generates future views conditioned on actions, while OpenNWM~\cite{opennwm} extends world-model pretraining to unlabeled videos through latent actions. RAE-NWM~\cite{raenwm} shifts dynamics modeling from pixel space to dense visual representations. To improve planning efficiency, SkipWorld~\cite{skipworld} adopts a coarse-to-fine evaluation strategy, screening candidates with a distilled multi-step predictor before autoregressive reranking.

Another line of research improves planning efficiency by predicting future states directly in compact latent spaces. CompACT~\cite{compact} encodes each visual observation as a small set of discrete tokens for action-conditioned prediction. ReL-NWM~\cite{relnwm} performs trajectory optimization by matching predicted terminal representations with goal-image features. LiteNWM~\cite{litenwm} shares visual encoding across candidates and jointly predicts their action-conditioned latent states at multiple horizons for efficient trajectory scoring. While enabling efficient visual foresight, these approaches primarily use world-model predictions to evaluate or refine proposed actions.

Recent world-action models further integrate future prediction into action generation. NavWM~\cite{navwm} generates multimodal trajectories through anchor-based forecasting and leverages visual foresight for selection. SWAM~\cite{swam} jointly generates intermediate RGB-D observations and trajectories. InJePA~\cite{injepa} couples goal-conditioned intention prediction with action-conditioned consequence prediction to progressively construct trajectories through stepwise feedback. In robotic manipulation and autonomous driving, Fast-WAM~\cite{fastwam} uses video prediction as a training objective but omits future roll-outs at inference, whereas GeoWAM~\cite{geowam} predicts future scene geometry for ego-trajectory estimation. Efficiently integrating visual foresight into both trajectory generation and evaluation remains challenging for real-time navigation.

\subsection{3D Geometric Priors and Predictive Representation Learning}
Recent visual foundation models provide rich geometric priors for embodied perception. Depth Anything V2~\cite{depthanythingv2} provides robust monocular depth estimation, while VGGT~\cite{vggt} captures multi-view geometric relationships directly from RGB observations. Such geometric priors can complement temporal motion cues to improve spatial understanding in visual navigation.

Predictive representation learning offers an efficient alternative to pixel-level future reconstruction. I-JEPA~\cite{ijepa} learns predictive representations using a target encoder updated through an exponential moving average. DINO-WM~\cite{dinowm} adopts a frozen pretrained visual encoder and performs goal-conditioned planning by minimizing the distance between predicted terminal features and goal-image features.

\section{Methodology}

\begin{figure*}[t]
\centering
\includegraphics[width=\textwidth]{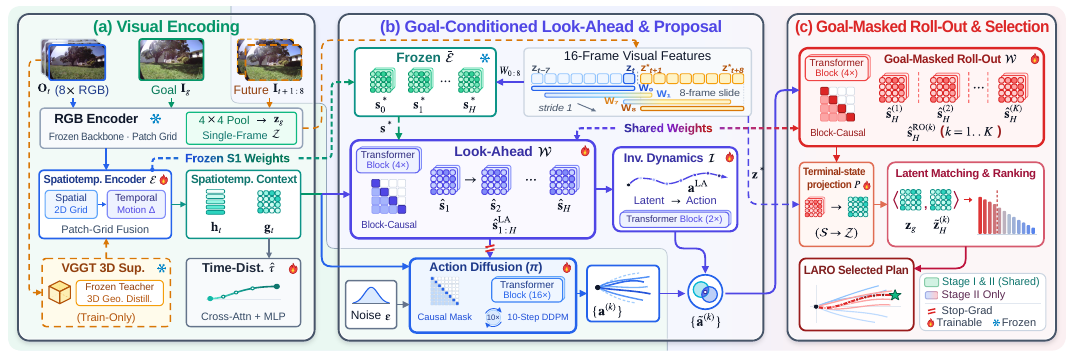}
\caption{\textbf{Overview of the \methodname{} Architecture and Two-Stage Pipeline.} \textit{Stage~I} trains the spatiotemporal encoder and diffusion policy on top of a frozen visual backbone with action diffusion, temporal-distance regression, and training-only VGGT 3D distillation to build a compact navigation latent space. \textit{Stage~II} freezes a Stage-I encoder replica for stationary future targets, co-training the shared dual-mode world model (LA/RO), inverse dynamics, and projection $P$, where foresight conditioning feeds detached LA states and drafts into the policy via gated inputs and cross-attention. At \textit{inference}, training-only branches are removed, running \figpanelmark{00855F}{a} visual encoding $\to$ \figpanelmark{5147BB}{b} LA draft and diffusion fusion $\to$ \figpanelmark{BD333A}{c} parallel goal-masked RO scoring and ranking.}
\label{fig:arch}
\end{figure*}

\subsection{Problem Formulation and Overall Framework}
Given a history window of $M = 8$ monocular RGB frames $O_t = \{\mathbf{I}_{t-M+1}, \dots, \mathbf{I}_t\}$ and a single target image $\mathbf{I}_g$, image-goal visual navigation aims to predict a sequence of $H = 8$ relative $\mathrm{SE}(2)$ waypoint increments $\mathbf{a}_{1:H} \in \mathbb{R}^{H\times 3}$, where $\mathbf{a}_k = (\Delta x_k, \Delta y_k, \Delta\psi_k)$ for $k = 1, \dots, H$, in the robot's current local frame without metric maps or external localization.

As illustrated in Fig.~\ref{fig:arch}, \methodname{} comprises a spatiotemporal visual frontend, a diffusion action policy $\pi$, and a lightweight latent world model $\mathcal{W}$. Stage~I jointly trains the visual frontend and $\pi$ to establish a compact navigation latent space $\mathcal{S}$. Stage~II introduces $\mathcal{W}$ and jointly optimizes the world model and policy under stationary latent supervision. At inference, $\mathcal{W}$ interacts with $\pi$ through goal-conditioned Look-Ahead and action-conditioned Roll-Out to guide trajectory generation and evaluate candidate plans.

\subsection{Stage I: Compact Navigation Spatiotemporal Latent Space and Policy Pretraining}
Stage~I establishes a compact spatiotemporal latent space $\mathcal{S}$ shared by navigation policy learning and world-model prediction. Through joint policy pretraining and 3D geometric distillation, the spatiotemporal encoder learns to compress multi-frame observations into navigation-relevant representations that capture ego-motion and scene geometry. We subsequently reuse a frozen copy of this encoder to transform future observation windows into stationary latent targets for Stage~II.

\subtopic{Visual Encoding and Policy Pretraining.}
Given $O_t$ and $\mathbf{I}_g$, \methodname{} employs a frozen visual backbone $E_{\mathrm{rgb}}$ together with a trainable spatiotemporal frontend organized along two specialized pathways:
\begin{itemize}
\item \textbf{History Spatiotemporal Encoding (Memory $\mathbf{h}_t$):} $E_{\mathrm{rgb}}$ extracts a patch grid per frame. Following STRNet~\cite{strnet}, the spatiotemporal encoder $\mathcal{E}$ uses two fusion blocks. Each block aggregates spatial neighbors on the patch grid and captures motion via temporal convolutions and multiscale frame differences. The encoder then pools each frame into a $4\times4$ grid of $L=16$ spatial tokens to form the history memory $\mathbf{h}_t$.
\item \textbf{Dual-Path Goal Representation ($\mathbf{g}_t$ and $\mathbf{z}_g$):} We use a relative goal representation $\mathbf{g}_t$ to condition Look-Ahead prediction and action generation, and a single-frame goal representation $\mathbf{z}_g$ to score predicted outcomes. To obtain $\mathbf{g}_t$, a trainable encoder processes the channel-concatenated goal and current images $(\mathbf{I}_g, \mathbf{I}_t)$ and pools the resulting features to a $4 \times 4$ grid. To obtain $\mathbf{z}_g$, we encode $\mathbf{I}_g$ with the frozen backbone $E_{\mathrm{rgb}}$, pool its features to a $4 \times 4$ grid, and apply layer normalization.
\end{itemize}
Stage~I jointly trains $\mathcal{E}$, the relative goal encoder, the temporal-distance head, and $\pi$ under three objectives. (i) The diffusion policy $\pi$ uses a 16-layer causal Transformer decoder with 384-dimensional embeddings and 8 attention heads. It cross-attends to $(\mathbf{h}_t,\mathbf{g}_t)$ to denoise $H$-step trajectories under the DDPM~\cite{ddpm} noise-prediction loss $\mathcal{L}_{\mathrm{act}}$. (ii) The temporal-distance head uses 8-head cross-attention over current-frame tokens from $\mathbf{h}_t$ and goal tokens $\mathbf{g}_t$, followed by a two-layer MLP that predicts the step distance $\hat{\tau}$ to the goal ($\mathcal{L}_{\mathrm{dist}}$). (iii) A frozen VGGT~\cite{vggt} teacher extracts dense 3D-aware patch features from history, current, and goal views. We distill these features into $\mathcal{E}$ and the relative goal encoder via cosine alignment ($\mathcal{L}_{\mathrm{geo}}$):
\begin{equation}
\label{eq:loss_stage1}
\mathcal{L}_{\mathrm{I}} = \mathcal{L}_{\mathrm{act}} + \lambda_{\tau}\mathcal{L}_{\mathrm{dist}} + \lambda_{g}\mathcal{L}_{\mathrm{geo}},
\end{equation}
where $\lambda_{\tau}$ and $\lambda_{g}$ balance the auxiliary losses. All VGGT branches are discarded at inference with zero test-time overhead.

\subtopic{Freezing the Navigation Latent Space.}
After Stage~I, we freeze a copy $\bar{\mathcal{E}}$ of the spatiotemporal encoder. To construct training targets, we slide an eight-frame window forward one frame at a time. For future step $k$, the window $W_k$ ends at time $t+k$. We encode $W_k$ with $\bar{\mathcal{E}}$ and use its layer-normalized token grid for the final frame as the target $\mathbf{s}^*_k \in \mathcal{S}$. For the single-frame goal feature $\mathbf{z}_g \in \mathcal{Z}$, $\mathrm{Pool}$ denotes the same spatial pooling followed by layer normalization.
\begin{equation}
\label{eq:latent_s}
\mathbf{s}^*_k = \bar{\mathcal{E}}(E_{\mathrm{rgb}}(W_k)), \qquad \mathbf{z}_g = \mathrm{Pool}(E_{\mathrm{rgb}}(\mathbf{I}_g)).
\end{equation}
Freezing $\bar{\mathcal{E}}$ keeps the target for each window fixed throughout Stage~II. The online encoder $\mathcal{E}$ continues to adapt and provides the history memory $\mathbf{h}_t$ for $\pi$ and $\mathcal{W}$. We denote the current state by $\mathbf{s}_0$.

\subsection{Stage II: Dual-Mode Latent World Model and Co-Training}
Stage~II formulates Look-Ahead and Roll-Out as two complementary conditional prediction tasks within the same latent space $\mathcal{S}$. Given a common observation history, both modes learn to predict the same future latent trajectory under different conditioning signals. Look-Ahead conditions on the goal while masking actions, whereas Roll-Out conditions on actions while masking the goal. This formulation enables a single lightweight world model $\mathcal{W}$ to learn both modes through shared parameters and supervision while remaining parameterized independently of the diffusion policy $\pi$.

\subtopic{Block-Causal Dual-Mode Architecture.}
$\mathcal{W}$ is a 4-layer block-causal Transformer decoder with 384-dimensional embeddings and 8 attention heads. Each future step $k\in\{1,\dots,H\}$ forms a block with one action slot and $L$ spatial query slots. Block-causal self-attention allows all tokens in block $k$ to attend to one another and to all preceding blocks. Cross-attention reads history memory $\mathbf{h}_t$ and optional goal context. By changing the action-slot embedding and exposing or masking the goal context in cross-attention, $\mathcal{W}$ switches between two complementary modes with shared weights:
\begin{enumerate}
\item \textbf{Look-Ahead---Goal-Conditioned Action Drafting:}
In Look-Ahead mode, a learned mask token $\mathbf{a}_{\varnothing}$ fills all $H$ action slots, and the world model attends to the history memory $\mathbf{h}_t$ and goal condition $\mathbf{g}_t$. A single forward pass predicts the future latent states $\hat{\mathbf{s}}^{\mathrm{LA}}_{1:H}$. The inverse-dynamics head $\mathcal{I}$, a 2-layer Transformer encoder with 6 attention heads, predicts each action $\mathbf{a}^{\mathrm{LA}}_k$ from adjacent latent pairs $(\hat{\mathbf{s}}^{\mathrm{LA}}_{k-1}, \hat{\mathbf{s}}^{\mathrm{LA}}_k)$ anchored at $\hat{\mathbf{s}}^{\mathrm{LA}}_0 = \mathbf{s}_0$ to produce a deterministic action draft $\mathbf{a}^{\mathrm{LA}}$:
\begin{equation}
\label{eq:la_mode}
\hat{\mathbf{s}}^{\mathrm{LA}}_{1:H} = \mathcal{W}(\mathbf{a}_{\varnothing}, \mathbf{h}_t, \mathbf{g}_t), \quad \mathbf{a}^{\mathrm{LA}} = \mathcal{I}(\mathbf{s}_0, \hat{\mathbf{s}}^{\mathrm{LA}}_{1:H}).
\end{equation}
For \emph{foresight conditioning}, we concatenate the spatially pooled Look-Ahead prediction at each step with its draft action and stop gradients through both inputs. The diffusion policy $\pi$ receives these features through a learned gate on its per-step action embeddings and as additional cross-attention tokens. At inference, the action draft $\mathbf{a}^{\mathrm{LA}}$ is fused with the sampled action sequences.

\item \textbf{Goal-Masked Roll-Out---Predictive Candidate Scoring:}
In Roll-Out mode, the candidate actions $\tilde{\mathbf{a}}$ fill the action slots, and the goal condition $\mathbf{g}_t$ is masked ($\varnothing$) in cross-attention. Given the history memory $\mathbf{h}_t$ and the candidate actions, the same world model predicts the resulting latent trajectory. The \emph{terminal-state projection} $P:\mathcal{S}\to\mathcal{Z}$ uses a separate two-layer MLP to map $\hat{\mathbf{s}}^{\mathrm{RO}}_H$ into the single-frame feature space:
\begin{equation}
\label{eq:ro_mode}
\hat{\mathbf{s}}^{\mathrm{RO}}_{1:H} = \mathcal{W}(\tilde{\mathbf{a}}, \mathbf{h}_t, \varnothing), \qquad \tilde{\mathbf{z}}_H = P(\hat{\mathbf{s}}^{\mathrm{RO}}_H).
\end{equation}
We score the candidate by averaging the cosine similarity between the projected terminal features $\tilde{\mathbf{z}}_H$ and goal features $\mathbf{z}_g$ over corresponding spatial tokens:
\begin{equation}
\label{eq:ro_score}
c(\tilde{\mathbf{a}}) = \frac{1}{L}\sum_{\ell=1}^{L} \cos(\tilde{\mathbf{z}}_{H,\ell},\, \mathbf{z}_{g,\ell}).
\end{equation}
\end{enumerate}

\begin{table*}[t]
\centering
\footnotesize
\setlength{\tabcolsep}{4pt}
\caption{\textbf{Main Image-Goal Planning Comparison Across Four Real-Robot Datasets.} Official NWM-protocol normalized ATE and RPE ($\downarrow$).}
\label{tab:main}
\begin{tabularx}{\textwidth}{l*{8}{Y}}
\toprule
\multirow{2}{*}{Method} & \multicolumn{2}{c}{RECON} & \multicolumn{2}{c}{SCAND} & \multicolumn{2}{c}{SACSoN / HuRoN} & \multicolumn{2}{c}{TartanDrive} \\
\cmidrule(lr){2-3}\cmidrule(lr){4-5}\cmidrule(lr){6-7}\cmidrule(lr){8-9}
 & ATE & RPE & ATE & RPE & ATE & RPE & ATE & RPE \\
\midrule
GNM~\cite{gnm} & 1.870 & 0.730 & 2.120 & 0.610 & 3.710 & 1.000 & 6.650 & 1.620 \\
NoMaD~\cite{nomad} & 1.950 & 0.530 & 2.240 & 0.490 & 3.730 & 0.960 & 6.320 & 1.310 \\
NWM + NoMaD $\times 16$~\cite{nwm} & 1.880 & 0.510 & 2.180 & 0.480 & 3.730 & 0.950 & 6.260 & 1.300 \\
NWM + NoMaD $\times 32$~\cite{nwm} & 1.790 & 0.490 & 2.190 & 0.470 & 3.680 & 0.950 & 6.250 & 1.290 \\
CompACT~\cite{compact} & 1.330 & 0.390 & 1.358 & 0.336 & --- & --- & --- & --- \\
DINO-Reg~\cite{raenwm} & 1.460 & 0.360 & 1.440 & 0.330 & 3.140 & 0.750 & --- & --- \\
RAE-NWM~\cite{raenwm} & 1.360 & 0.370 & 1.140 & 0.280 & 2.910 & 0.700 & 5.990 & 1.250 \\
SkipWorld~\cite{skipworld} & 1.190 & 0.340 & \ranktwo{0.980} & 0.280 & 4.860 & 1.040 & 5.740 & 1.200 \\
OpenNWM~\cite{opennwm} & 1.120 & 0.350 & \ranktwo{0.980} & \ranktwo{0.270} & 5.699\rlap{$^\ddagger$} & 1.225\rlap{$^\ddagger$} & 5.530 & 1.160 \\
SWAM~\cite{swam} & \ranktwo{0.930} & 0.430 & 1.150 & 0.340 & --- & --- & \ranktwo{1.550} & \ranktwo{0.680} \\
LiteNWM$^\dagger$~\cite{litenwm} & 0.944 & \ranktwo{0.265} & 2.604 & 0.564 & \ranktwo{1.400} & \ranktwo{0.478} & 3.637 & 0.790 \\
\larorow\textbf{\methodname{}} & \rankone{0.866} & \rankone{0.238} & \rankone{0.922} & \rankone{0.258} & \rankone{1.346} & \rankone{0.455} & \rankone{1.366} & \rankone{0.363} \\
\larobottomrule
\end{tabularx}
\par\vspace{2pt}
\parbox{\textwidth}{\scriptsize
  \textbf{Bold} and \underline{underlined} values mark the best and second-best results per column. $^\dagger$We re-evaluated LiteNWM from official weights trained without TartanDrive.\\[1pt]
  $^\ddagger$We obtained the marked results using the official OpenNWM checkpoint.}
\end{table*}

\subtopic{Stage-II Co-Training Objective.}
Keeping $\bar{\mathcal{E}}$ permanently frozen, Stage~II fine-tunes the Stage-I modules ($\mathcal{E}$, relative goal encoder, temporal-distance head, and $\pi$) at a reduced learning rate while jointly optimizing $(\mathcal{W}, \mathcal{I}, P)$ and the parameters used for foresight conditioning. Let $\mathcal{M} = \{\mathrm{LA}, \mathrm{RO}\}$ (with $\hat{\mathbf{s}}^{\mathrm{RO}}_{1:H}$ unrolled under recorded actions $\mathbf{a}^*_{1:H}$ during training), $\mathbf{z}^*_{1:H} = \mathrm{Pool}(E_{\mathrm{rgb}}(\mathbf{I}_{t+1:t+H})) \in \mathcal{Z}$ denote the frozen single-frame features of observed future frames, and $\mathcal{U} = \{\mathbf{s}^*_{1:H}, \hat{\mathbf{s}}^{\mathrm{LA}}_{1:H}, \hat{\mathbf{s}}^{\mathrm{RO}}_{1:H}\}$:
\begin{equation}
\label{eq:stage2_terms}
\begin{aligned}
\mathcal{L}_{\mathrm{wm}} &= \tfrac{1}{2}\sum_{m \in \mathcal{M}}\bigl[1 - \cos(\hat{\mathbf{s}}^m_{1:H}, \mathbf{s}^*_{1:H}) + \tfrac{1}{2}\operatorname{MSE}(\hat{\mathbf{s}}^m_{1:H}, \mathbf{s}^*_{1:H})\bigr], \\
\mathcal{L}_{\mathrm{proj}} &= \tfrac{1}{2}\sum_{m \in \mathcal{M}}\bigl(1 - \cos(P(\hat{\mathbf{s}}^m_{1:H}), \mathbf{z}^*_{1:H})\bigr), \\
\mathcal{L}_{\mathrm{id}} &= \tfrac{1}{3}\sum_{\tilde{\mathbf{s}} \in \mathcal{U}} \operatorname{MSE}(\mathcal{I}(\mathbf{s}_0, \tilde{\mathbf{s}}), \mathbf{a}^*_{1:H}).
\end{aligned}
\end{equation}
We average token-wise cosine similarities over $H$ steps and $L$ spatial tokens. Mean squared error (MSE) averages over all $H\times L\times 384$ latent elements in $\mathcal{L}_{\mathrm{wm}}$ and $H\times 3$ action elements in $\mathcal{L}_{\mathrm{id}}$. We combine the dynamics, projection, and inverse dynamics losses with the Stage~I objective and future VGGT cosine distillation as follows:
\begin{equation}
\label{eq:loss_stage2}
\mathcal{L}_{\mathrm{II}} = \mathcal{L}_{\mathrm{I}} + \lambda_{w}\mathcal{L}_{\mathrm{wm}} + \lambda_{p}\mathcal{L}_{\mathrm{proj}} + \lambda_{i}\mathcal{L}_{\mathrm{id}} + \lambda_{f}\mathcal{L}_{\mathrm{geo}}^{\mathrm{fut}},
\end{equation}
where $\lambda_{w}, \lambda_{p}, \lambda_{i}, \lambda_{f}$ weight the respective loss terms. At inference, future-window supervision ($W_{1:H}$) is omitted, while the frozen replica $\bar{\mathcal{E}}$ runs once on the cached patch grid $E_{\mathrm{rgb}}(O_t)$ alongside $\mathcal{E}$ to extract $\mathbf{s}_0 \in \mathcal{S}$ in the same locked space as $\hat{\mathbf{s}}^{\mathrm{LA}}_{1:H}$.

\subsection{Unified Dual-Mode Planning Pipeline}
\methodname{} achieves efficient online planning by reusing visual features and restricting world-model computation to two forward passes per navigation query. A single Look-Ahead pass predicts a full-horizon latent trajectory and provides a shared action draft for diffusion sampling, followed by a single batched Roll-Out pass that evaluates all candidate trajectories in parallel. As illustrated in Fig.~\ref{fig:arch}(a)--(c), the planning pipeline consists of three steps.

\subtopic{1) Single-Pass Visual Encoding and Look-Ahead.}
We encode the observation history and goal image once per query. In Look-Ahead mode, $\mathcal{W}$ uses the history memory $\mathbf{h}_t$ and relative goal condition $\mathbf{g}_t$ to predict one latent trajectory. Given the current state $\mathbf{s}_0$ and this trajectory, the inverse-dynamics head produces a single action draft $\mathbf{a}^{\mathrm{LA}}$ shared by all candidates (Eq.~(\ref{eq:la_mode})). We cache the single-frame goal features $\mathbf{z}_g$ for scoring.

\subtopic{2) Multimodal Diffusion Sampling and Look-Ahead Fusion.}
The diffusion policy $\pi$ initializes $K=16$ action sequences with independent Gaussian noise. It denoises each sequence over 10 DDPM steps using the same cached visual context and foresight conditioning to obtain $\{\mathbf{a}^{(k)}\}_{k=1}^{K}$. After denoising, we fuse each sampled sequence with the shared Look-Ahead draft. At each waypoint step $j=1,\dots,H$, the fused action increment for candidate $k$ is the equal-weight average $\tilde{\mathbf{a}}^{(k)}_j = 0.5\,\mathbf{a}^{(k)}_j + 0.5\,\mathbf{a}^{\mathrm{LA}}_j$.

\subtopic{3) Goal-Masked Roll-Out.}
We evaluate all $K$ candidates in a single batched Roll-Out pass. With the goal condition masked, $\mathcal{W}$ predicts each candidate's outcome from its action sequence and the cached history. We apply the terminal-state projection $P$ to each predicted terminal state and rank candidates by spatial cosine similarity to $\mathbf{z}_g$ (Eq.~(\ref{eq:ro_score})).

\section{Experiments and Analysis}

\subsection{Datasets and Experimental Setup}
\label{sec:exp_setup}

\subtopic{Open-Loop Planning.}
We follow NWM's unified open-loop evaluation protocol~\cite{nwm,opennwm,raenwm,skipworld,swam} to evaluate image-goal planning on four real-robot datasets spanning outdoor navigation (RECON~\cite{recon}, TartanDrive~\cite{tartandrive}) and social navigation (SCAND~\cite{scand}, SACSoN/HuRoN~\cite{sacson}). Each \methodname{} query comprises $M=8$ RGB history frames and a goal image, with $H=8$ future local waypoints as the reference. Absolute trajectory error (ATE) measures the root-mean-square planar position error over the eight waypoints. Relative pose error (RPE) measures the root-mean-square error in the seven displacements between consecutive waypoints. We normalize both errors by each dataset's waypoint spacing and report three-seed means for \methodname{} and for LiteNWM~\cite{litenwm}, which we re-evaluate from its official checkpoint. Table~\ref{tab:main} covers navigation policies, video and dense-feature world models, compact latent world models, and world-action models.

\subtopic{Closed-Loop Simulation.}
Following the open-source NavDP Isaac Sim benchmark setup~\cite{navdp} (wheeled robot, MPC tracker, and termination criteria), we evaluate \methodname{}, GNM~\cite{gnm}, NoMaD~\cite{nomad}, and LiteNWM~\cite{litenwm} using monocular RGB observations and checkpoints trained on real data. The benchmark comprises 200 Easy and Hard episodes across 20 cluttered scenes, with start-to-goal distances of 3--10\,m. An episode succeeds when the robot comes within 1.0\,m of the goal. We report success rate (SR), success weighted by path length (SPL), minimum distance to the goal, and the fraction of episodes classified as stuck.

\subtopic{Closed-Loop Quadruped Trials.}
We test \methodname{}, GNM, and NoMaD zero-shot on a quadruped with a forward-facing monocular RGB camera. All three use the same low-level controller. Each trial uses a single fixed goal image. Long-range goals are initially out of view, requiring autonomous exploration and obstacle avoidance. We report SR and total collisions over 10 trials per method in each of six indoor and outdoor scenarios. We count each distinct collision and allow navigation to continue unless the robot gets stuck. \methodname{} runs on a Jetson Orin NX Super with TensorRT FP16.

\subtopic{Implementation Details.}
We train a single navigation model on approximately 13K trajectory segments from the official training splits of the four datasets. We resize input images to $224\times224$ and use Depth Anything V2~\cite{depthanythingv2} ViT-S as the frozen visual backbone. We initialize the trainable relative goal encoder with the same pretrained weights. We use eVGGT~\cite{evggt} as the frozen teacher for training-only geometric distillation. Both stages use AdamW and BF16. Stage~I uses a learning rate of $10^{-4}$ with loss weights $(\lambda_{\tau}, \lambda_{g}) = (0.2, 0.1)$. In Stage~II, the target encoder remains frozen, newly introduced modules use $10^{-4}$, pretrained modules use $2.5\times10^{-5}$, and the loss weights are $(\lambda_{w}, \lambda_{p}, \lambda_{i}, \lambda_{f}) = (0.5, 0.5, 0.5, 0.2)$. Unless otherwise specified, we use 10 DDPM steps and rank $K=16$ candidates by Roll-Out score. Based on our empirical evaluation, we average the four highest-scoring candidates at each time step to obtain the final plan $\hat{\mathbf{a}}_{1:H}$.

\subsection{Open-Loop Planning Results and Inference Cost}
\begin{figure}[!t]
\centering
\includegraphics[width=\columnwidth]{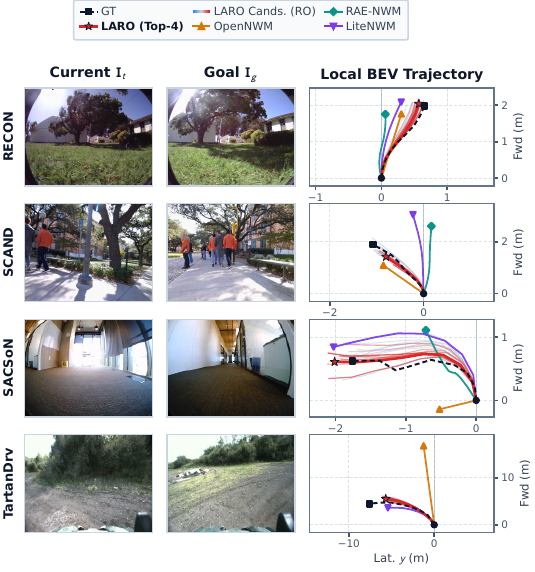}
\caption{\textbf{Qualitative Open-Loop Comparisons Across Four Real-Robot Datasets.} \methodname{}'s $K = 16$ candidates are colored from blue to red by RO score. RAE-NWM has no official TartanDrive checkpoint.}
\label{fig:qual_open}
\end{figure}

As shown in Table~\ref{tab:main}, \methodname{} achieves the lowest ATE and RPE on all four real-robot datasets, with macro averages of 1.125 and 0.328, respectively, outperforming end-to-end navigation policies, video and dense-feature world models, and compact latent world models. Across the three datasets evaluated by SWAM, namely RECON, SCAND, and TartanDrive, \methodname{} reduces mean ATE from 1.210 to 1.051 and mean RPE from 0.483 to 0.286. These results suggest that combining Look-Ahead draft fusion with goal-masked Roll-Out verification improves local waypoint consistency across diverse embodiments. Fig.~\ref{fig:qual_open} shows qualitative trajectories colored by Roll-Out score.

\subtopic{Inference Cost.}
With 16 candidates and 10 DDPM denoising steps, \methodname{} takes 19.87\,ms per planning query on a single RTX~3090 using TensorRT~10.9 with mixed FP16 precision (50.33 queries/s). We average latency over 100 CUDA-synchronized queries after 20 warm-up runs. Timing covers visual encoding, Look-Ahead drafting, diffusion sampling, candidate fusion, and batched Roll-Out scoring, and excludes host-side image preprocessing and data transport.

\subsection{Component Ablations and Candidate Budget}
\label{sec:ablation}

\begin{table}[!t]
\centering
\footnotesize
\setlength{\tabcolsep}{3pt}
\newcommand{\dashkey}{\rule{2.5pt}{1pt}\hspace{1.5pt}\rule{2pt}{1pt}}
\newcommand{\solidkey}{\rule{6pt}{1pt}}
\newcommand{\curvekey}[3]{\textcolor[HTML]{#1}{\raisebox{.25ex}{#2}\makebox[6pt]{$\scriptstyle#3$}\raisebox{.25ex}{#2}}}
\newcommand{\yes}{$\checkmark$}
\newcommand{\noopt}{$\times$}
\caption{\textbf{Component Ablations Across Four Datasets.} Normalized macro ATE and RPE. \yes\ enabled, \noopt\ disabled, --- not applicable. The four marked rows use the same Stage~II weights and correspond to Fig.~\ref{fig:k_scaling}.}
\label{tab:ablation}
\begin{tabularx}{\columnwidth}{Xcccc}
\toprule
\textbf{Single plan} & VGGT & LA fusion & ATE$\downarrow$ & RPE$\downarrow$ \\
\midrule
Stage~I diffusion & \noopt & --- & 1.505 & 0.432 \\
Stage~I diffusion & \yes & --- & 1.433 & 0.415 \\
\cmidrule{1-5}
Stage~II diffusion & \yes & \noopt & 1.359 & 0.392 \\
LA draft only & \yes & --- & \ranktwo{1.277} & \rankone{0.355} \\
Fused plan & \yes & \yes & \rankone{1.247} & \rankone{0.355} \\
\midrule
\textbf{Stage~II ($K=16$)} & LA fusion & RO selection & ATE$\downarrow$ & RPE$\downarrow$ \\
\midrule
\curvekey{52657B}{\dashkey}{\blacksquare}\enspace Sample mean & \noopt & \noopt & 1.236 & 0.354 \\
\curvekey{7446B5}{\dashkey}{\blacklozenge}\enspace LA fusion & \yes & \noopt & 1.179 & 0.339 \\
\curvekey{1666AF}{\solidkey}{\bullet}\enspace RO selection & \noopt & \yes & 1.175 & 0.343 \\
\larorow\curvekey{B52236}{\solidkey}{\blacktriangle}\enspace \textbf{LARO} & \yes & \yes & \rankone{1.125} & \rankone{0.328} \\
Independent LA + RO & \yes & \yes & \ranktwo{1.139} & \ranktwo{0.330} \\
\bottomrule
\end{tabularx}\par\vspace{2pt}
\parbox{\columnwidth}{\scriptsize
\textit{VGGT} denotes geometric distillation. The \textit{LA draft} is the action sequence decoded from predicted latent states via inverse dynamics. \textit{LA fusion} averages each diffusion sample with the draft. \textit{RO selection} averages the four highest-scoring candidates.}
\end{table}

\begin{figure}[!t]
\centering
\includegraphics[width=\columnwidth]{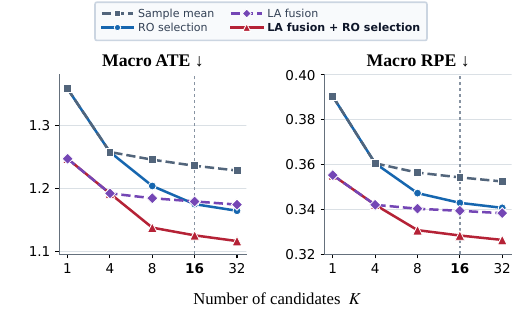}
\caption{LA fusion and RO selection jointly yield the lowest errors at 8, 16, and 32 candidates. At 1 and 4, RO retains all candidates, so the curves overlap in pairs. Vertical dashed lines mark the default of 16 candidates.}
\label{fig:k_scaling}
\end{figure}

\begin{itemize}
\item \textbf{Geometric distillation and co-training.} VGGT distillation reduces Stage~I ATE and RPE by 4.8\% and 3.9\%, respectively (Table~\ref{tab:ablation}). The 3D priors may help the visual encoder capture scene layout, providing spatial cues for trajectory generation. After Stage~II co-training with the world model, the diffusion policy achieves a further 5.2\% reduction in ATE and 5.5\% in RPE even without additional conditioning at inference. This suggests that co-training improves the diffusion policy's own ability to generate trajectories.
\item \textbf{LA draft generation and fusion.} Decoding predicted LA states via inverse dynamics alone yields 6.0\% lower ATE and 9.4\% lower RPE than a single Stage~II diffusion sample. This suggests that predicted states encode useful action cues, providing a motion prior. Fusing the draft with a diffusion sample further lowers ATE to 1.247 at the same RPE of 0.355. LA fusion reduces both errors relative to the sample mean at all five candidate budgets (Fig.~\ref{fig:k_scaling}). The deterministic draft thus complements diverse diffusion samples with consistent goal guidance.
\item \textbf{RO selection and candidate budget.} At $K=16$, LA fusion and RO selection each reduce planning errors and work best together. Compared with averaging all fused candidates, RO selection lowers ATE from 1.179 to 1.125 and RPE from 0.339 to 0.328. This suggests that matching predicted visual outcomes to the goal helps the world model select more accurate trajectories. We use $K=16$ since doubling it to 32 reduces each error by less than 1\%.
\item \textbf{Parameter sharing.} We train both Stage~II variants from the same Stage~I checkpoint. In the independent variant, LA and RO are trained jointly but have separate world model decoders, inverse dynamics heads, and projection heads. Under identical settings, the shared model yields lower macro ATE and RPE with fewer parameters (Table~\ref{tab:ablation}). This suggests that parameter sharing may improve coordination between LA and RO and regularize training by encouraging both modes to jointly learn navigation dynamics.
\end{itemize}

\begin{table}[!t]
\centering
\footnotesize
\setlength{\tabcolsep}{2.3pt}
\caption{\textbf{Zero-Shot Closed-Loop Navigation in Isaac Sim.} Each method is evaluated on 200 episodes with a 1.0\,m goal radius. Bold and underlined values mark the best and second-best results per metric.}
\label{tab:sim}
\begin{tabularx}{\columnwidth}{Xcccc}
\toprule
Method & SR$\uparrow$ (\%) & SPL$\uparrow$ (\%) & MinDist$\downarrow$ (m) & Stuck$\downarrow$ (\%) \\
\midrule
GNM~\cite{gnm} & 29.5 & 28.4 & 3.491 & 52.5 \\
NoMaD~\cite{nomad} & 33.0 & 32.9 & 3.032 & 51.0 \\
LiteNWM~\cite{litenwm} & 24.5 & 24.5 & 3.721 & 69.5 \\
\midrule
\multicolumn{5}{l}{\textbf{\methodname{} inference variants}} \\
No fusion or selection & 34.5 & 34.4 & 2.967 & 47.5 \\
LA fusion only & 36.0 & 35.9 & 3.003 & \rankone{38.0} \\
RO selection only & \ranktwo{39.5} & \ranktwo{39.4} & \ranktwo{2.902} & \ranktwo{40.5} \\
\larorow\textbf{\methodname{} (full)} & \rankone{41.5} & \rankone{40.8} & \rankone{2.866} & 44.5 \\
\larobottomrule
\end{tabularx}
\end{table}

\begin{figure}[!t]
\centering
\includegraphics[width=\columnwidth]{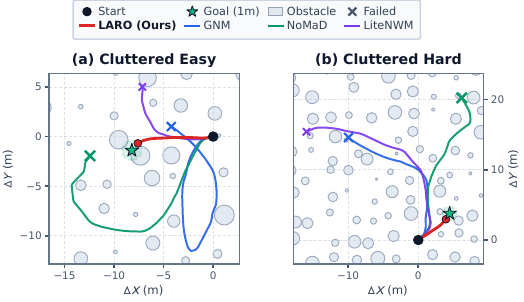}
\caption{\textbf{Zero-Shot Closed-Loop Trajectories in Isaac Sim.} Representative episodes on (a) \textit{Cluttered Easy} and (b) \textit{Cluttered Hard}.}
\label{fig:qual_sim}
\end{figure}

\subsection{Closed-Loop Navigation in Simulation}
\label{sec:sim}

In 200 zero-shot Isaac Sim episodes, \methodname{} reaches the goal 83 times (41.5\%), exceeding NoMaD (33.0\%) by 8.5 percentage points (Table~\ref{tab:sim}). SPL rises from 32.9\% to 40.8\% and MinDist falls from 3.032 to 2.866\,m. For goals 7--10\,m away, SR is 29.2\% for \methodname{} versus 18.8\% for NoMaD. \methodname{} achieves 49.0\% SR on Easy and 34.0\% on Hard episodes (Fig.~\ref{fig:qual_sim}).

\begin{table}[!t]
\centering
\footnotesize
\setlength{\tabcolsep}{2pt}
\caption{\textbf{Real-Robot Zero-Shot Closed-Loop Deployment.} Six indoor/outdoor scenarios (10 trials per method per scenario; SR: success rate in \%, Coll.: collision count). Bold and underlined values mark the best and second-best results per metric in each row.}
\label{tab:realworld}
\setlength{\aboverulesep}{0pt}
\setlength{\belowrulesep}{0pt}
\renewcommand{\arraystretch}{1.4}
\begin{tabularx}{\columnwidth}{@{}ll*{4}{Y}*{2}{>{\columncolor{laromint}}Y}}
\toprule
\multirow{2}{*}{Env.} & \multirow{2}{*}{Complexity} & \multicolumn{2}{c}{GNM~\cite{gnm}} & \multicolumn{2}{c}{NoMaD~\cite{nomad}} & \multicolumn{2}{>{\columncolor{laromint}}c}{\textbf{\methodname{}}} \\
\cmidrule(lr){3-4}\cmidrule(lr){5-6}\cmidrule(lr){7-8}
 & & SR$\uparrow$ & Coll.$\downarrow$ & SR$\uparrow$ & Coll.$\downarrow$ & SR$\uparrow$ & Coll.$\downarrow$ \\
\midrule
\multirow{3}{*}{Indoor} & Easy & \rankone{100} & \rankone{0} & 60 & 3 & \ranktwo{80} & \rankone{0} \\
 & Cluttered & 10 & 8 & \ranktwo{60} & \ranktwo{7} & \rankone{80} & \rankone{2} \\
 & Long-Range & 0 & 10 & \ranktwo{70} & \ranktwo{2} & \rankone{100} & \rankone{0} \\
\midrule
\multirow{3}{*}{Outdoor} & Easy & \ranktwo{70} & \ranktwo{2} & \ranktwo{70} & \ranktwo{2} & \rankone{90} & \rankone{1} \\
 & Cluttered & 10 & 7 & \ranktwo{60} & \ranktwo{4} & \rankone{80} & \rankone{2} \\
 & Long-Range & 0 & 3 & \rankone{90} & \rankone{0} & \rankone{90} & \rankone{0} \\
\midrule
\multicolumn{2}{@{}l}{\textbf{Overall (60 Trials)}} & 31.7 & 30 & \ranktwo{68.3} & \ranktwo{18} & \rankone{86.7} & \rankone{5} \\
\bottomrule
\end{tabularx}
\end{table}

\begin{figure}[!t]
\centering
\includegraphics[width=\columnwidth]{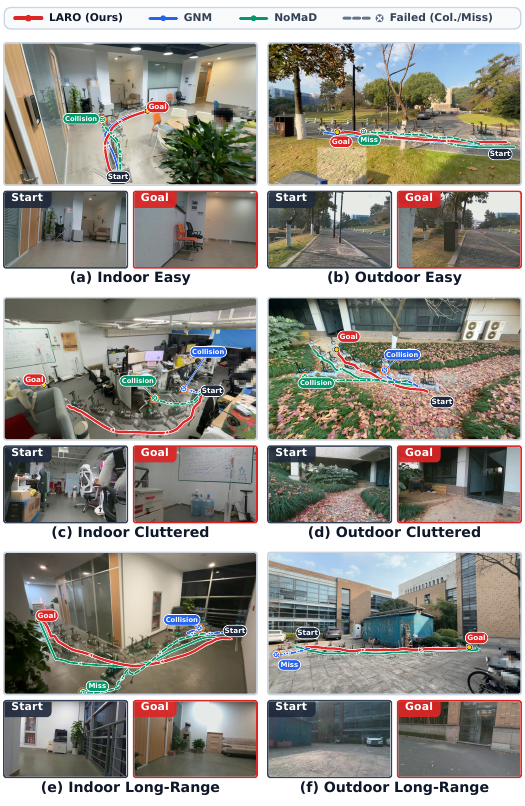}
\caption{\textbf{Real-Robot Zero-Shot Closed-Loop Trajectories.} Qualitative comparisons across six indoor and outdoor quadruped scenarios.}
\label{fig:qual_real}
\end{figure}

\subtopic{Closed-loop ablations.}
LA draft fusion and RO selection individually raise SR from 34.5\% to 36.0\% and 39.5\%, respectively. Together they yield the highest SR (41.5\%) and SPL (40.8\%) and lowest MinDist (2.866\,m). Action-conditioned RO scoring raises SR by 5.0 percentage points without fusion and 5.5 with fusion.

Across the four variants, lower open-loop ATE (Table~\ref{tab:ablation}) corresponds to higher closed-loop SR. LA draft fusion alone yields the lowest stuck rate (38.0\%).

\subsection{Real-Robot Closed-Loop Deployment}
\subtopic{Overall deployment results.}
Across the six quadruped scenarios, \methodname{} reaches the goal in 52 of 60 trials (86.7\%), compared with 41 of 60 for NoMaD (68.3\%) and 19 of 60 for GNM (31.7\%). \methodname{} records five collisions, compared with 18 for NoMaD and 30 for GNM (Table~\ref{tab:realworld}).

\subtopic{Performance by scenario.}
Across the indoor and outdoor cluttered routes, \methodname{} succeeds in 16 of 20 trials with four collisions, compared with 12 of 20 and 11 collisions for NoMaD. On long-range routes, \methodname{} succeeds in 10/10 indoor and 9/10 outdoor trials with zero collisions. GNM performs best on the indoor easy route, completing all ten trials compared with eight for \methodname{}. Fig.~\ref{fig:qual_real} shows example runs from all six scenarios.

Field observations also reveal remaining failure modes: goal-position overshoots and over-turning during sharp bends toward obstacles or grass.

\section{Conclusion and Limitations}
\label{sec:conclusion}

We introduced \methodname{} for image-goal navigation, using a shared latent world model to draft and evaluate local trajectories. A frozen encoder supplies spatiotemporal training targets, and the world model predicts candidate outcomes in this feature space without decoding future images. Ablations show that Look-Ahead draft fusion and Roll-Out selection complement each other. Together, they reduce open-loop ATE from 1.236 to 1.125 and raise simulated closed-loop success from 34.5\% to 41.5\%. In open-loop tests, \methodname{} achieved the lowest reported ATE and RPE on all four datasets. In zero-shot quadruped trials, it reached the goal in 52 of 60 runs with five collisions, compared with 41 successes and 18 collisions for NoMaD.

\subtopic{Limitations.}
When the current and goal views differ by nearly $180^\circ$ and overlap minimally, goal similarity can provide an ambiguous directional cue. Monocular relative waypoints remain susceptible to metric scale drift during high-speed off-road driving (TartanDrive). In our current implementation, the impact of averaging the four highest-scoring trajectories on preserving distinct motion modes remains to be investigated. Future work will explore multi-view memory to resolve directional ambiguity and visual odometry to calibrate waypoint scale.

{\footnotesize
\let\oldthebibliography\thebibliography
\renewcommand{\thebibliography}[1]{\oldthebibliography{#1}\hfuzz=0.6pt}
\bibliographystyle{IEEEtran}
\bibliography{references}
}

\end{document}